%% file: main.tex
\documentclass[10pt,twocolumn,letterpaper]{article}
\usepackage[pagenumbers]{wacv}
\usepackage[T1]{fontenc}
\usepackage{algorithm}
\usepackage{algpseudocode}
\definecolor{wacvblue}{rgb}{0.21,0.49,0.74}
\usepackage[pagebackref,breaklinks,colorlinks,allcolors=wacvblue]{hyperref}

\title{Sensitivity-Guided Knot Allocation for Compact 2D Gaussian Video}
\author{Ryohei~Goto\qquad Hiroaki~Santo\qquad Shunsuke~Saruwatari\qquad Takuya~Fujihashi\\
The University of Osaka}
\hypersetup{
  pdftitle={Sensitivity-Guided Knot Allocation for Compact 2D Gaussian Video},
  pdfauthor={Ryohei Goto, Hiroaki Santo, Shunsuke Saruwatari, Takuya Fujihashi}
}

\begin{document}
\maketitle

\input{sections/0_abstract}
\input{sections/1_intro}
\input{sections/2_relatedworks}
\input{sections/3_method}
\input{sections/4_experiments}
\input{sections/5_conclusion}

{
    \small
    \bibliographystyle{ieeenat_fullname}
    \bibliography{main}
}

\input{sections/appendix}

\end{document}

%% file: sections/0_abstract.tex
\begin{abstract}
Storage limits video dataset scaling. We propose a compact 2D Gaussian video representation and a budget-constrained construction method for dataset compaction. Our main contributions are (1) a representation with a variable number of temporal control points (knots) for each Gaussian attribute trajectory and (2) a method that allocates knots under a per-video storage budget using rendering-sensitivity-weighted approximation-error reduction per additional byte. Experiments on UVG and UVG-VCM show a favorable trade-off between reconstruction quality and storage cost relative to the baselines at the evaluated low storage ratios. On our reconstructed UVG-VCM videos, frozen SAM2.1 achieves mask-propagation performance close to that on the original videos.
\end{abstract}

%% file: sections/1_intro.tex
\section{Introduction}
\label{sec:intro}

\begin{figure*}[t]
    \centering
    \makeatletter
    \ifdefined\Gread@transgroupfalse
        \let\Gread@transgrouptrue\Gread@transgroupfalse
    \fi
    \makeatother
    \includegraphics[width=\textwidth]{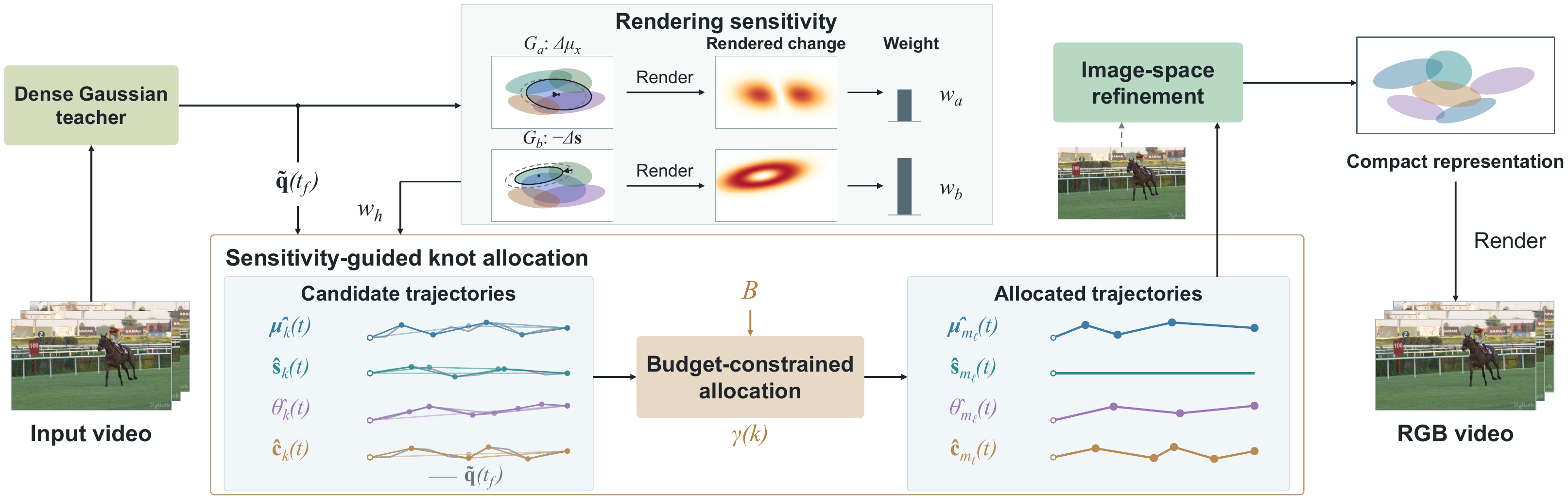}
    \caption{Overview of the proposed method. Teacher trajectories and
    rendering sensitivities guide candidate construction, followed by
    budget-constrained knot allocation and image-space refinement.}
    \label{fig:short-overview}
\end{figure*}

Large-scale image and video datasets support visual and multimodal foundation models~\cite{radford2021clip,ravi2025sam2}.
Their storage requirements motivate dataset compaction.
Mentzer and Montanari examine the trade-off between training image count and storage per image under a fixed total storage budget~\cite{mentzer2024storage}.
As a first step toward compact training datasets, we fix the retained video set and study per-video representations.

Neural rendering has been explored for compact video representation.
NeRV~\cite{chen2021nerv} encodes videos in neural network parameters,
while Gaussian-based methods~\cite{bond2025gaussianvideo,sun2024splatter,wang2025gsvc}
use explicit Gaussian primitives.
Temporal changes in Gaussian attributes can be described by frame-wise
values or parameterized trajectories.
For example, SplineGS represents dynamic 3D Gaussian position trajectories
with control points and adaptively prunes them using projected trajectory
error~\cite{park2025splinegs}.
Even simple 3D motion can induce nonlinear image-plane changes in position
and shape, which a 2D Gaussian representation must encode as attribute trajectories.
These trajectories can require different levels of temporal detail.
However, this geometric criterion does not explicitly account for how
approximation errors affect rendered RGB differently across Gaussians
and attributes when choosing control-point counts.

We propose a compact 2D Gaussian video representation and a sensitivity-guided construction method under a per-video storage budget. Each attribute trajectory uses a base value and a piecewise-linear temporal residual, with its own knot count. A Gaussian teacher model fitted to the target video supplies reference trajectories and local rendering sensitivities that quantify how small attribute changes affect rendered RGB. We select knot counts under the shared budget by comparing sensitivity-weighted approximation-error reduction per additional byte. Experiments on UVG and UVG-VCM show a favorable trade-off between reconstruction quality and storage cost compared with NeRV and GSVC at nearby measured low storage ratios. On our reconstructed UVG-VCM videos, frozen SAM2.1 achieves mask-propagation performance close to that on the original videos.

%% file: sections/2_relatedworks.tex
\section{Related Work}
\label{sec:related-work}

\noindent\textbf{Data representations under storage constraints.}
Dataset distillation has explored neural-field and Gaussian representations
of synthetic training samples~\cite{shin2025ddif,jiang2026gsdd}, as well as
joint optimization of storage cost and the distillation
objective~\cite{bao2025rateutility}.
Whereas Mentzer and Montanari study storage allocation at the dataset
level~\cite{mentzer2024storage}, we fix the retained video set and study
allocation within each video.

\noindent\textbf{Compact video representations.}
NeRV and HNeRV use neural representations~\cite{chen2021nerv,chen2023hnerv}, while GaussianVideo, VGR, and VeGaS use explicit Gaussians for reconstruction and editing~\cite{bond2025gaussianvideo,smolak2026vegas,sun2024splatter}. For temporal simplification, SplineGS adaptively prunes control points in dynamic 3D Gaussian position trajectories~\cite{park2025splinegs}. In 2D, GSVC exploits inter-frame propagation and attribute differences, controlling storage through Gaussian count and attribute quantization~\cite{wang2025gsvc}. Our method selects knot counts for 2D Gaussian attribute trajectories under a shared per-video storage budget using rendering-sensitivity-weighted approximation-error reduction per additional byte.

%% file: sections/3_method.tex
\section{Method}
\label{sec:method}

We represent a video with 2D Gaussians and allocate knots to their
attribute trajectories under a prescribed storage budget.
The central idea is to weight trajectory approximation errors by their
estimated effects on rendered images and allocate storage based on
error reduction and additional storage cost.
We construct and select knot candidates using teacher trajectories and
sensitivities, followed by image-space refinement.
Fig.~\ref{fig:short-overview} summarizes the pipeline.

\subsection{Compact Gaussian Attribute Trajectories}
\label{sec:short-representation}

For a video of $T>1$ frames with resolution $H\times W$, we normalize
frame times as $t_f=f/(T-1)$, where $f=0,\ldots,T-1$.
Each of the $N$ Gaussians defines four tracks: position,
positive axis scales, in-plane rotation, and RGB coefficients,
with dimensions 2, 2, 1, and 3, respectively.
The $4N$ tracks are indexed by $\ell$, with dimension $d_\ell$.
For a track of dimension $d=d_\ell$, write $\mathbf q(t)=\mathbf b+\mathbf r(t)$ with base attribute $\mathbf b$ and piecewise-linear residual $\mathbf r(t)$; track indices are omitted.

For $m\geq1$, a track stores $m$ residual control vectors
$\mathbf v_j\in\mathbb R^d$ at non-origin knots. Their times satisfy
\hbox{$0=\tau_0<\cdots<\tau_m=1$}, with the origin residual
$\mathbf v_0=\mathbf0$ implicit and the terminal residual learnable.
For \hbox{$j=0,\ldots,m-1$} and $t\in[\tau_j,\tau_{j+1}]$, we evaluate
the residual by linear interpolation:
\begin{equation}
    \begin{aligned}
        \mathbf r(t)&=(1-\beta)\mathbf v_j+\beta\mathbf v_{j+1},\\
        \beta&=(t-\tau_j)/(\tau_{j+1}-\tau_j).
    \end{aligned}
    \label{eq:short-interpolation}
\end{equation}
Knot counts and continuous interior times can vary across tracks,
while components within a track share the same times.
For $m=0$, $\mathbf r(t)\equiv\mathbf0$ and the attribute is static.
At decoding, we evaluate these trajectories and render their attributes
with the Gaussian renderer, clipping the output RGB
image to $[0,1]$.

\begin{figure*}[t]
    \centering
    \includegraphics[width= \textwidth]{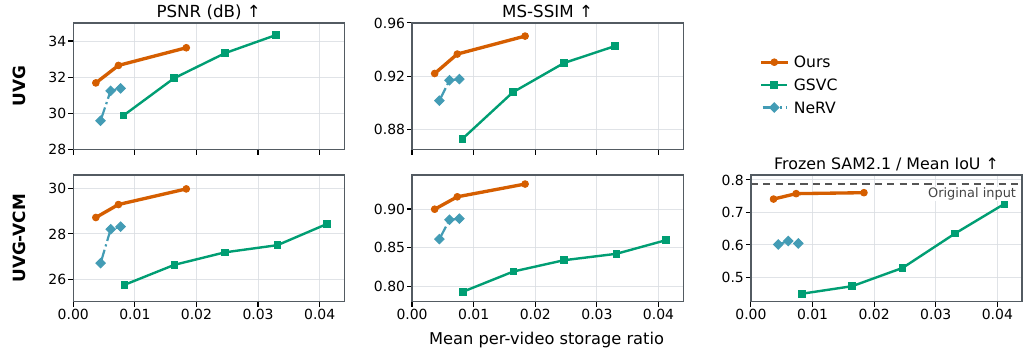}
    \caption{Left two columns: PSNR and MS-SSIM on UVG (top) and UVG-VCM (bottom).
    Bottom right: frozen SAM2.1 mask-propagation IoU on reconstructed UVG-VCM videos.
    Horizontal axis: mean per-video storage ratio; markers: dataset averages;
    bottom-right horizontal dashed line: original-video input.}
    \label{fig:exp-results}
    \label{fig:exp-rd}
    \label{fig:exp-sam2}
\end{figure*}

\subsection{Teacher Trajectories and Rendering Sensitivity}
\label{sec:short-teacher}

We fit a static model to the first frame, then extend it to a teacher with $T-1$ non-origin knots at observed frame times for each track.
With knot times fixed, we optimize the base attributes and residual
control values against all input frames using the image reconstruction loss
\begin{equation}
    \begin{aligned}
        \ell_{\mathrm{img}}(\mathbf Y,\mathbf I)
        &=\operatorname{MSE}(\mathbf Y,\mathbf I)\\
        &\quad+0.01\,[1-\operatorname{SSIM}
        (\operatorname{clip}_{[0,1]}(\mathbf Y),\mathbf I)].
    \end{aligned}
    \label{eq:short-image-loss}
\end{equation}
Here, $\mathbf I$ is an input RGB frame normalized to $[0,1]$,
and $\mathbf Y$ is its raw rendering. The trained teacher supplies reference trajectories
$\widetilde{\mathbf q}(t_f)$ and base attributes
$\widetilde{\mathbf b}$ for each track.

When approximating teacher trajectories, we define local sensitivities
at the teacher solution to quantify how attribute errors of equal
magnitude affect rendering differently.
Let $\mathbf J_f$ be the Jacobian of the vectorized raw
RGB rendering with respect to all effective Gaussian attributes,
evaluated at the teacher state of frame $f$, and let $M=3HW$.
For component $h$ of track $\ell$, its sensitivity over sampled
frames $\mathcal S$ is
\begin{equation}
    s_h=\frac{1}{|\mathcal S|M}
    \sum_{f\in\mathcal S}
    \|\mathbf J_f[:,(\ell,h)]\|_2^2.
    \label{eq:short-sensitivity}
\end{equation}
A small perturbation $\delta$ to this component alone produces an
approximate mean-squared RGB change of $s_h\delta^2$, averaged
over $\mathcal S$.

To avoid forming $\mathbf J_f$, we estimate sensitivities by
backpropagating independent Rademacher probes $\mathbf z_{f,p}$:
\begin{equation}
    \mathbf g_{f,p}=\mathbf J_f^{\mathsf T}\mathbf z_{f,p}/\sqrt M.
    \label{eq:short-probes}
\end{equation}
Averaging the squared components of $\mathbf g_{f,p}$ over sampled
frames and probes estimates $s_h$ in Eq.~\eqref{eq:short-sensitivity};
applying a positive floor yields $w_h$.
These time-shared weights define a local diagonal image-error surrogate,
omitting cross-component terms.

\subsection{Sensitivity-Guided Knot Allocation}
\label{sec:short-allocation}

\noindent\textbf{Sensitivity-weighted candidate construction.}
For each track, we fix its base attributes to the teacher values
and construct a candidate for each count $k=0,\ldots,K_{\max}$, where
$K_{\max}$ is the maximum candidate knot count.
Its knot times and residual control values define a candidate
attribute trajectory $\widehat{\mathbf q}_k(t)$ using the representation
in Sec.~\ref{sec:short-representation}, with $\widehat q_{k,h}$ and
$\widetilde q_h$ denoting the candidate and teacher components,
respectively.
We evaluate its approximation to the teacher using
\begin{equation}
    E(k)=\sum_{f=0}^{T-1}\sum_{h=1}^{d}w_h
    \bigl(\widehat q_{k,h}(t_f)-\widetilde q_h(t_f)\bigr)^2.
    \label{eq:short-candidate-error}
\end{equation}
We compare a finite set of knot-time proposals, including uniform
placements and those derived from existing candidates.
For each proposal, we fit residual controls by component-wise least
squares at fixed times, then project the scale residual controls so the
resulting scales satisfy positivity and axis-ratio constraints.
For each count, we retain the lowest-error candidate satisfying the
trajectory constraints.
This search does not guarantee globally optimal time placements.
We construct these per-track candidate tables independently of the requested budget.

\noindent\textbf{Budget-constrained allocation.}
Base attributes, residual control values, and interior times are
stored directly in FP32. A $k$-knot candidate for a $d$-component
track stores $kd$ scalar residual control values and $\max(k-1,0)$
interior times, giving the variable storage cost
\begin{equation}
    C(k)=4dk+4\max(k-1,0).
    \label{eq:short-cost}
\end{equation}
Let $R_0$ denote the storage cost of base attributes and knot counts
plus reserved overhead, and let $B$ be the total byte budget.
Writing $E_\ell(k)$ and $C_\ell(k)$ for the error and variable storage
cost of a candidate for track $\ell$, we formulate the selection of
knot counts $m_\ell$ as
\begin{equation}
    \begin{aligned}
        \min_{\{m_\ell\}}\quad &\sum_\ell E_\ell(m_\ell)\\
        \text{subject to}\quad&
        R_0+\sum_\ell C_\ell(m_\ell)\leq B,\\
        &m_\ell\in\{0,\ldots,K_{\max}\}.
    \end{aligned}
    \label{eq:short-budget}
\end{equation}
We approximate the allocation greedily, starting all tracks with zero
knots for $B\ge R_0$.
From a current count $m$, we score transitions to every $k>m$ by
error reduction per additional byte:
\begin{equation}
    \gamma(k)=
    \frac{E(m)-E(k)}{C(k)-C(m)},\qquad k>m.
    \label{eq:short-gain}
\end{equation}
At each step, we select the largest positive score across all tracks
among transitions fitting the remaining budget, stopping when no such
transition exists.
Transitions may skip counts, and the selected knot configurations
need not be nested.

The model is accepted only if its exact serialized size, including
the binary header and required metadata, is at most $B$.
The stored model and required metadata suffice for decoding.

\begin{figure*}[ht]
    \centering
    \includegraphics[width=\textwidth]{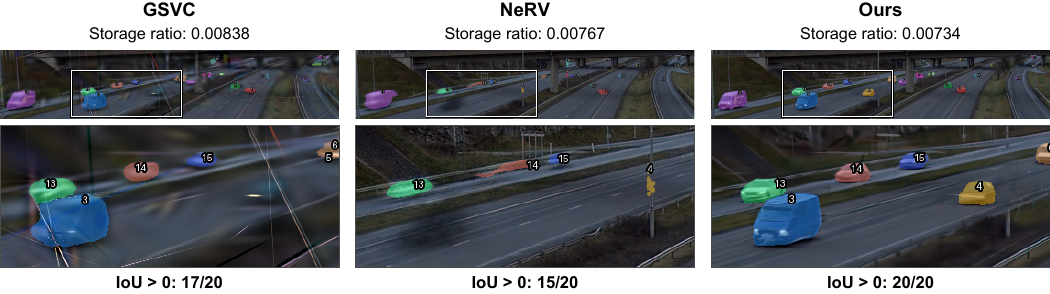}
    \caption{Frozen SAM2.1 masks for HighwayView frame 24.
    Top: common crop; bottom: boxed-region enlargement.
    Colors identify the same objects; counts indicate objects overlapping ground truth.}
    \label{fig:exp-sam2-qualitative}
\end{figure*}

\subsection{Image-Space Refinement}
\label{sec:short-refinement}

The candidate errors provide a local, separable surrogate for
rendering changes relative to the teacher. We therefore refine the
allocated model jointly against the input video in image space.
With $N$ and knot counts fixed, we optimize all base attributes,
selected residual control values, and interior times using only the
frame-averaged loss in Eq.~\eqref{eq:short-image-loss}.
We maintain the trajectory constraints throughout refinement.

%% file: sections/4_experiments.tex
\section{Experiments}
\label{sec:experiments}

\subsection{Experimental Setup}
\label{sec:exp-setup}

We evaluate reconstruction quality across storage costs on seven UVG
videos~\cite{mercat2020uvg} and three UVG-VCM
videos~\cite{partanen2026uvgvcm}, fitting each method per video
to the first 50 frames (\hbox{$1920\times1080$}).
We also evaluate mask propagation with frozen SAM2.1
on reconstructed UVG-VCM videos.
Our method uses $N=10\mathrm{k}$, $20\mathrm{k}$, and $50\mathrm{k}$ Gaussians,
with respective pre-quantization FP32 storage budgets $B$ of
2,242,865, 4,485,730, and 11,214,325 bytes.
We perform 20,000 teacher updates and 10,000 refinement updates,
and evaluate the 16-bit quantized results.
We compare with GSVC~\cite{wang2025gsvc} at varying Gaussian counts
and NeRV-S~\cite{chen2021nerv}.
For NeRV-S, we train for 300 epochs, prune 40\% of its weights,
and fine-tune for 100 more epochs.
The pruned model uses 4-, 6-, and 8-bit quantization.

For each video, we define the storage ratio relative to raw RGB8 as
\hbox{$\rho=S/(24HWT)$}.
For $S$, we use the estimated bit count of quantized parameters and required
metadata for our method, the reported quantized bit count for GSVC,
and the complete serialized stream size in bits for NeRV.
PSNR and MS-SSIM~\cite{wang2003msssim} are computed on floating-point RGB
and averaged over frames within each video.
We average these metrics and $\rho$ equally over videos within each dataset.

We input reconstructed UVG-VCM RGB8 videos to frozen
SAM2.1 Hiera large~\cite{ravi2025sam2} and propagate masks from
the same first-frame boxes.
Excluding the initial frame, we average IoU equally over valid frames,
objects, and videos, in that order.

\subsection{Reconstruction Quality}
\label{sec:exp-reconstruction}

In the left two columns of Figure~\ref{fig:exp-rd}, our method achieves
higher PSNR and MS-SSIM than GSVC at nearby measured storage ratios
in the low-storage region on both datasets.
Our lowest-storage setting also has a smaller storage ratio and higher
values in both metrics than all plotted NeRV points.
Both metrics improve with storage ratio across our measured settings.

These results may partly stem from allocating storage to temporal
variations useful for reconstruction based on rendering sensitivity
and additional storage cost.
Subsequent image-space refinement may also correct rendering errors
not fully captured by independent trajectory approximation.

\subsection{Evaluation with Frozen SAM2}
\label{sec:exp-sam2}

In the bottom-right panel of Figure~\ref{fig:exp-sam2}, even our
lowest-storage setting has a smaller storage ratio and higher mean IoU
than all plotted GSVC and NeRV points.
Mean IoU improves with storage ratio, but the gain from the intermediate
to the largest setting is small, and a gap to original-video input
remains at all settings.
Figure~\ref{fig:exp-sam2-qualitative} provides a qualitative comparison
at nearby storage ratios.

The high IoU may reflect the preservation of cues such as object
contours and appearance through the representation of temporal changes
in position, shape, and color.
Many of the key cues may already be retained at the intermediate setting,
so further reconstruction improvements may have limited impact on IoU.

%% file: sections/5_conclusion.tex
\section{Conclusion}
\label{sec:conclusion}

We presented a compact video representation and a construction method
that allocates storage across temporal trajectories of Gaussian
attributes using rendering sensitivity and additional storage cost.
Evaluations show favorable reconstruction
quality at the measured small storage ratios and mask-propagation
performance close to original-video input with frozen SAM2.1 on UVG-VCM.
A limitation of our work is that Gaussian count is prescribed;
an overly large count can leave insufficient budget for temporal detail.
Future learning and adaptation experiments could further assess how
allocating a fixed total storage budget between retained video count
and representation fidelity affects performance.

%% file: sections/appendix.tex
\clearpage
\onecolumn
\appendix
\captionsetup{hypcap=false}
\setcounter{figure}{0}
\setcounter{table}{0}
\renewcommand{\thefigure}{S\arabic{figure}}
\renewcommand{\thetable}{S\arabic{table}}
\renewcommand{\theHfigure}{appendix.\arabic{figure}}
\renewcommand{\theHtable}{appendix.\arabic{table}}

\noindent\makebox[\textwidth]{\Large\bfseries Appendix}\par
\vspace{6pt}

\noindent\begin{minipage}[t]{\dimexpr(\textwidth-\columnsep)/2\relax}
\vspace{0pt}
\setlength{\parindent}{1pc}
\section{Implementation Details}
\label{app:implementation}

All GPU experiments were conducted using NVIDIA A800 GPUs.
GSVC was run with PyTorch 2.6.0 and CUDA 12.4, NeRV with
PyTorch 1.8.1 and CUDA 11.1, and SAM 2.1 inference with
PyTorch 2.5.1 and CUDA 12.4.

For sensitivity estimation, we use zero-based frame indices
$0, 12, 25, 37,$ and $49$, generating two independent Rademacher
probes per frame.
For candidate construction, we set the maximum knot count to
$K_{\max}=12$.
We select the top three time locations under each of the
sensitivity-weighted scores for residual error and second differences.
After constructing the candidate tables, we perform one sweep
of time-placement refinement.
For image-space refinement, we use Adam.
Each pass visits every frame once in a randomly shuffled order,
with one full-resolution frame per update.
The post-quantization bit count $S$ includes the active quantized
parameters, per-track knot counts, quantization metadata, and
structural information required for decoding.

\par
\end{minipage}\hfill
\begin{minipage}[t]{\dimexpr(\textwidth-\columnsep)/2\relax}
\vspace{0pt}
\setlength{\parindent}{1pc}
We use the official GSVC implementation.\footnotemark
The NeRV-S configuration used in our experiments has
3,314,705 parameters.
The upsampling factors of its five NeRV blocks are
$5, 3, 2, 2,$ and $2$, respectively, and we use Swish activations.
The training loss is $0.7L_1+0.3(1-\operatorname{SSIM})$.
We apply magnitude-based global unstructured pruning to the
weights of the fully connected and convolutional layers.

\section{Additional Reconstruction Results}
\label{app:reconstruction}

Figure~\ref{fig:app-rgb} shows full-frame RGB reconstructions.
Our method achieves higher quality than GSVC and NeRV.
Table~\ref{tab:app-runtime} reports GPU reconstruction times.
Our method achieves substantially faster reconstruction than NeRV, although GSVC remains faster.
\noindent\begin{minipage}{\linewidth}
\centering
\captionof{table}{GPU reconstruction time (s) for 50 frames.}
\label{tab:app-runtime}
\small
\begin{tabular}{lrrr}
\hline
Dataset & GSVC & NeRV & Ours \\
\hline
UVG & 0.0419 & 1.9561 & 0.1555 \\
UVG-VCM & 0.0463 & 1.9720 & 0.1485 \\
\hline
\end{tabular}
\end{minipage}

\par
\end{minipage}\par
\footnotetext{\urlstyle{same}\url{https://github.com/LonganWANG-cs/GSVC}}
\vspace{6pt}

\noindent\begin{minipage}{\textwidth}
    \centering
    \includegraphics[width=\linewidth]{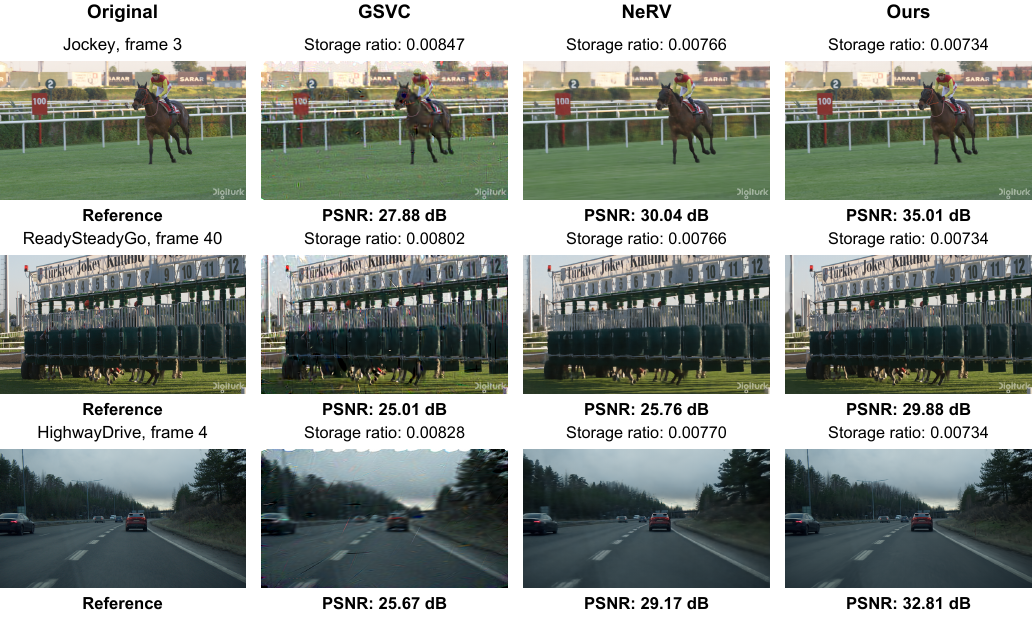}
    \captionof{figure}{Full-frame RGB comparisons with storage ratios and PSNR (dB).}
    \label{fig:app-rgb}
\end{minipage}